\pdfoutput=1
\documentclass[conference]{Template/IEEEtran}
\IEEEoverridecommandlockouts

\usepackage{cite}
\usepackage{amsmath,amssymb,amsfonts}
\usepackage{graphicx}
\usepackage{textcomp}
\usepackage{booktabs}
\usepackage{multirow}
\usepackage[table]{xcolor}

\def\BibTeX{{\rm B\kern-.05em{\sc i\kern-.025em b}\kern-.08em
    T\kern-.1667em\lower.7ex\hbox{E}\kern-.125emX}}

\begin{document}

\title{Bayesian Graphical Memory for Active Evidence Retrieval in Large Language Models}

\author{\IEEEauthorblockN{Haowen Wan, Wenqing Zhou, Zhaoyang Li, Qianqian Yang}
\IEEEauthorblockA{Zhejiang University, Hangzhou, China}
\thanks{This work is partly supported by the National Key R\&D Program of China under Grant No. 2025YFF0514602, and by the National Natural Science Foundation of China (NSFC) under Grant No. 62571487. This preprint presents the conceptual framework and preliminary empirical findings of our approach; full algorithmic specifications, implementation details, and extended analyses will be detailed in an upcoming full version.}
}

\maketitle

\begin{abstract}
Equipping large language models (LLMs) with external knowledge through retrieval-augmented generation (RAG) has become standard for knowledge-intensive reasoning. Yet prevailing vector- and graph-based retrieval pipelines organize external corpora via semantic similarity or deterministic entity-relation links. Lacking an explicit joint probability distribution over task variables, such systems struggle to exploit statistical dependencies across historical records or to judge which missing observations matter most under partial observability. In this paper, we introduce a retrieval-augmented reasoning framework grounded in updatable Bayesian graphical memory. Our approach abstracts recurring task variables and discrete states from historical records into a Bayesian network that explicitly captures conditional dependencies. Given a query with incomplete evidence, the framework performs Bayesian inference to estimate target posteriors, measures predictive uncertainty via posterior entropy, and prioritizes unobserved candidate evidence by expected information gain. Observed evidence, inferred posteriors, and uncertainty summaries are then fused with the textual input to guide LLM prediction. Evaluations across six LLMs demonstrate consistent improvements over vector- and graph-based baselines in predictive accuracy, retrieval efficiency, and continual memory updating.
\end{abstract}


\section{Introduction}
External knowledge retrieval enables large language models (LLMs) to ground predictions beyond static parametric memory, offering a strong foundation for knowledge-intensive tasks \cite{lewis2020rag,guu2020realm}. Recent advances in retrieval-augmented language modeling further underscore the benefits of maintaining external, refreshable knowledge stores \cite{borgeaud2022retro,izacard2023atlas}. In record-centric reasoning, however, valuable knowledge lies not only inside individual documents but also in statistical regularities emerging across historical records. Under partial observability, dependable inference requires both determining how observed variables constrain target outcomes and identifying which missing observations would be most informative.

Prevailing RAG systems organize external corpora primarily through dense vectors or knowledge graphs. Vector-based pipelines fetch text chunks by learned semantic relevance \cite{karpukhin2020dpr,khattab2020colbert,izacard2022contriever}, whereas graph-based pipelines link entities and relations via neighborhoods, paths, and community summaries \cite{edge2025graphrag,guo2025lightrag,gutierrez2025hipporag2,zhu2025kg2rag}. Although effective for locating related facts, neither paradigm defines a joint probability distribution over task variables. Consequently, they offer limited explicit support for calibrating predictive confidence or measuring how unobserved evidence would shift a target prediction given currently available observations.

Effective evidence selection must therefore evaluate candidate observations by their expected contribution to resolving predictive uncertainty. Self-reflective and corrective retrieval methods critique retrieval necessity and context sufficiency \cite{asai2024selfrag,yan2026crag}, while long-context studies show that extra text does not necessarily improve evidence utilization \cite{liu2024lost}. Embedding-level Bayesian retrieval introduces uncertainty into relevance scoring \cite{ngartera2026bayesianrag}, yet relevance alone cannot distinguish redundant facts from evidence that resolves remaining target ambiguity.

Probabilistic graphical models (PGMs) naturally address this gap by encoding conditional dependencies and supporting principled inference under partial evidence \cite{koller2009pgm}. While recent studies pair LLMs with Bayesian networks for single-query reasoning or expert-assisted modeling \cite{feng2025bird,huang2026bayesagent,babakov2025scalability,zhang2026bnstructure,qiu2026bayesianteaching,cypko2026bnrag}, we investigate PGMs as reusable, updatable external memory within RAG, shifting retrieval from similarity matching to active uncertainty reduction.

\begin{figure*}[t]
    \centering
    \includegraphics[width=0.90\linewidth]{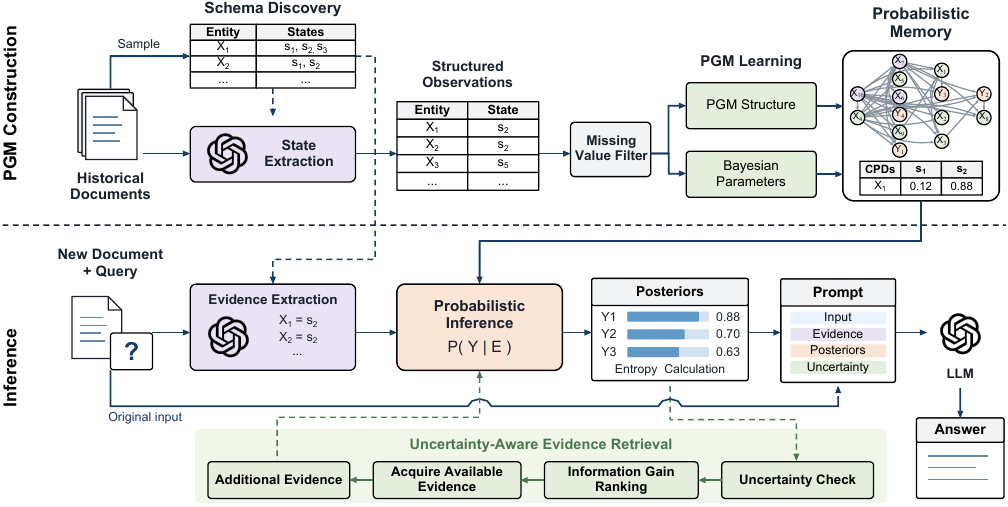}
    \caption{The overall architecture of the proposed Bayesian graphical memory framework.}
    \label{fig:framework}
\end{figure*}

In this paper, we present an active retrieval-augmented framework centered on Bayesian graphical memory (Fig.~\ref{fig:framework}). Our approach abstracts historical records into a Bayesian network capturing statistical dependencies across task variables. At inference time, Bayesian inference yields posterior distributions over target variables, average posterior entropy quantifies predictive uncertainty, and expected information gain prioritizes supplementary observations \cite{krause2005informationgain}. The resulting probabilistic summaries and acquired evidence are then fused with the original text to guide LLM prediction. Our main contributions are threefold:
\begin{itemize}
    \item We propose a retrieval-augmented paradigm that organizes historical records into updatable Bayesian graphical memory to support evidence-conditioned LLM inference.
    \item We formulate an active evidence selection mechanism that measures predictive uncertainty via posterior entropy and ranks unobserved candidate evidence by expected information gain.
    \item We validate the framework across six LLMs against vector- and graph-based baselines, demonstrating consistent gains in predictive accuracy, efficiency, targeted evidence supplementation, and incremental memory updating.
\end{itemize}

\section{Related Works}

\subsection{Retrieval-Augmented Generation}
Dense vector RAG pipelines such as DPR \cite{karpukhin2020dpr} match queries and passages in embedding space. To reduce noise from irrelevant contexts, Self-RAG \cite{asai2024selfrag} uses self-reflection tokens to critique retrieved segments, while Bayesian RAG \cite{ngartera2026bayesianrag} accounts for embedding-level uncertainty during retrieval. However, indexing isolated chunks limits cross-record statistical modeling and often surfaces redundant context.

Graph-based RAG organizes external corpora into explicit entity-relation topologies. GraphRAG \cite{edge2025graphrag} constructs hierarchical community summaries for global sensemaking, LightRAG \cite{guo2025lightrag} pairs dual-level graph indexing with vector search, and HyperGraphRAG \cite{luo2025hypergraphrag} employs hyperedges to represent higher-order $n$-ary entity relations. Despite richer connectivity, these frameworks rely on deterministic topology or semantic proximity rather than a joint probability distribution over task variables, leaving target uncertainty and the value of missing evidence unquantified.

\subsection{Probabilistic Reasoning for LLMs}
Integrating LLMs with Bayesian networks (BNs) \cite{koller2009pgm} has developed along two main lines. One uses LLM semantic priors or retrieved text to support BN structure discovery and expert modeling \cite{babakov2025scalability,zhang2026bnstructure,cypko2026bnrag}. Another employs probabilistic scaffolds to improve LLM inference under uncertainty: BIRD \cite{feng2025bird} maps textual inputs to abductive BNs for trustworthy probability estimation, BayesAgent \cite{huang2026bayesagent} verbalizes latent conditional distributions for agentic reasoning, and Bayesian teaching \cite{qiu2026bayesianteaching} aligns LLM belief updating with probabilistic rules.

Rather than building static expert graphs or single-query reasoning scaffolds, our framework learns an updatable BN directly from historical records as reusable external memory within RAG, using Bayesian inference and expected information gain to actively govern both evidence retrieval and LLM prediction.

\begin{table*}[t]
    \centering
    \caption{Overall performance on SimSUM. $T_{\mathrm{KB}}$ denotes recorded KB construction time;
    $T_{\mathrm{ret}}$ and $T_{\mathrm{gen}}$ denote mean per-query retrieval and final generation latencies. Bold and underline indicate the best and second-best results within each LLM group, respectively.}
    \label{tab:overall_performance}
    \setlength{\tabcolsep}{3pt}
    \renewcommand{\arraystretch}{1.10}
    \fontsize{7.5}{9}\selectfont
    \begin{tabular*}{\textwidth}{@{\extracolsep{\fill}}llrrrrrrr@{}}
    \toprule
    \multirow{2}{*}{LLM} 
    & \multirow{2}{*}{Method} 
    & \multicolumn{4}{c}{Accuracy (\%) $\uparrow$} 
    & \multicolumn{3}{c}{Time (s) $\downarrow$} \\
    \cmidrule(lr){3-6}\cmidrule(lr){7-9}
    & & Inf. & Pneu. & Anti. & Days 
    & $T_{\mathrm{KB}}$ & $T_{\mathrm{ret}}$ & $T_{\mathrm{gen}}$ \\
    \midrule
    
    \multirow{4}{*}{\shortstack{DeepSeek-\\V4-Flash}}
    & Vector RAG 
    & \underline{75.10} & 97.20 & \underline{78.40} & 8.40 
    & \textbf{73.440} & \textbf{0.054} & 1.280 \\
    & LightRAG 
    & 73.50 & 97.10 & 71.90 & \underline{21.50} 
    & 57118.598 & \underline{2.109} & 1.755 \\
    & HyperGraphRAG 
    & 68.20 & \textbf{98.30} & \textbf{79.30} & 20.10 
    & 48445.971 & 11.518 & \textbf{1.212} \\
    & Ours 
    & \textbf{79.10} & \underline{98.10} & 77.80 & \textbf{27.30} 
    & \underline{33390.140} & 4.430 & \underline{1.244} \\
    \midrule
    
    \multirow{4}{*}{\shortstack{Qwen3.8-\\Flash}}
    & Vector RAG 
    & \underline{73.10} & 98.00 & 79.20 & 21.80 
    & \textbf{40.440} & \textbf{0.048} & \underline{1.586} \\
    & LightRAG 
    & 73.00 & 98.70 & 78.40 & \underline{24.90} 
    & 103093.289 & \underline{3.315} & 2.135 \\
    & HyperGraphRAG 
    & 72.20 & \underline{99.00} & \underline{79.40} & 22.70 
    & 70102.339 & 16.743 & 1.819 \\
    & Ours 
    & \textbf{86.10} & \textbf{99.10} & \textbf{80.10} & \textbf{28.50} 
    & \underline{40715.749} & 3.439 & \textbf{1.332} \\
    \midrule
    
    \multirow{4}{*}{\shortstack{MiMo-\\V2.5-Pro}}
    & Vector RAG 
    & 76.60 & 97.10 & 79.80 & 7.75 
    & \textbf{43.061} & \textbf{0.048} & \underline{1.456} \\
    & LightRAG 
    & \underline{78.20} & 98.60 & 78.80 & \underline{25.30} 
    & 129535.384 & 5.839 & 5.868 \\
    & HyperGraphRAG 
    & 75.20 & \textbf{99.00} & \textbf{80.00} & 22.90 
    & 60849.487 & 26.106 & 2.733 \\
    & Ours 
    & \textbf{81.80} & \underline{98.80} & \underline{79.90} & \textbf{29.30} 
    & \underline{35770.304} & \underline{2.661} & \textbf{1.222} \\
    \midrule
    
    \multirow{4}{*}{\shortstack{Claude\\Haiku 5.5}}
    & Vector RAG 
    & \underline{76.60} & 95.80 & \underline{79.25} & 11.95 
    & \textbf{40.707} & \textbf{0.051} & \textbf{1.533} \\
    & LightRAG 
    & 76.40 & \textbf{98.05} & 78.70 & \underline{21.70} 
    & 71132.976 & \underline{1.872} & \underline{1.541} \\
    & HyperGraphRAG 
    & \textbf{79.65} & \underline{97.75} & \textbf{79.55} & 20.05 
    & 24430.501 & 5.806 & 2.273 \\
    & Ours 
    & 75.50 & 96.75 & 79.20 & \textbf{27.05} 
    & \underline{20655.963} & 2.108 & 1.568 \\
    \midrule
    
    \multirow{4}{*}{\shortstack{GPT-6\\Luna}}
    & Vector RAG 
    & 74.50 & 97.60 & \textbf{79.65} & 22.15 
    & \textbf{38.831} & \textbf{0.050} & \textbf{1.423} \\
    & LightRAG 
    & 74.35 & \underline{98.50} & 79.30 & \underline{26.50} 
    & 54286.615 & \underline{2.359} & 2.513 \\
    & HyperGraphRAG 
    & \textbf{80.25} & 98.05 & 79.45 & 25.45 
    & 61946.395 & 11.419 & 2.564 \\
    & Ours 
    & \underline{80.05} & \textbf{98.55} & \underline{79.50} & \textbf{28.35} 
    & \underline{43019.457} & 4.396 & \underline{1.458} \\
    \midrule
    
    \multirow{4}{*}{\shortstack{Gemini 3.5\\Flash-Lite}}
    & Vector RAG 
    & 74.45 & 96.20 & 78.20 & 14.25 
    & \textbf{64.553} & \textbf{0.052} & \underline{1.117} \\
    & LightRAG 
    & \underline{76.50} & \textbf{99.10} & \underline{79.55} & \underline{21.85} 
    & 31671.572 & 1.488 & 1.284 \\
    & HyperGraphRAG 
    & 70.05 & \underline{98.00} & 77.90 & 20.35 
    & 30145.061 & 3.723 & 1.663 \\
    & Ours 
    & \textbf{81.80} & \textbf{99.10} & \textbf{81.00} & \textbf{28.05} 
    & \underline{25583.993} & \underline{1.387} & \textbf{1.043} \\
    \bottomrule
    \end{tabular*}
\end{table*}

\section{Proposed Method}

As shown in Fig.~\ref{fig:framework}, our framework operates in two coupled stages: constructing an external probabilistic graphical memory from historical records and performing active evidence retrieval and LLM inference at query time.

\subsection{Probabilistic Memory Construction}
Given historical records $\mathcal{D}=\{d_n\}_{n=1}^{N}$, the framework builds a structured probabilistic memory capturing statistical dependencies among task-relevant variables. An LLM-assisted abstraction stage identifies recurring entities and attributes across the corpus under a unified schema $\mathcal{S}=\{(X_i,\Omega_i)\}_{i=1}^{K}$ specifying candidate variables and their discrete state spaces, and converts each record $d_n$ into structured assignments alongside available structured attributes and recorded outcomes.

To ensure compact, reliable modeling, sparsity-aware variable filtering removes highly sparse variables prior to graph learning, yielding a structured dataset over $m$ retained variables $\mathbf{X}=(X_1,\ldots,X_m)$. Reusing the same schema at query time aligns offline memory with online evidence extraction. From these structured observations, our method learns a compact directed acyclic dependency graph $\widehat{\mathcal{G}}$ balancing data fit and structural complexity, and estimates regularized conditional probability distributions $\widehat{\Theta}$. The learned structure and parameters form the updatable probabilistic memory $\mathcal{M}=(\widehat{\mathcal{G}},\widehat{\Theta})$, supporting exact inference and continual refreshing as new records arrive.

\subsection{Uncertainty-Guided Evidence Retrieval}
Given a new document $d$ and query $q$, our framework identifies the target variables $\mathcal{Y}=\{Y_j\}_{j=1}^{L}$ and extracts initial evidence $\mathcal{E}=\{X_i=x_i:i\in\mathcal{O}\}$ over observed non-target variables using the memory schema. Conditioning on $\mathcal{E}$, Bayesian inference over $\mathcal{M}$ computes the posterior distribution of each target $Y_j$:
\begin{equation}
    p_j(y\mid\mathcal{E})
    =
    \frac{P_{\mathcal{M}}(Y_j=y,\mathcal{E})}
    {\displaystyle\sum_{y'\in\Omega_{Y_j}}
    P_{\mathcal{M}}(Y_j=y',\mathcal{E})},
    \label{eq:target_posterior}
\end{equation}
where $\Omega_{Y_j}$ is the state space of $Y_j$ and unobserved variables are marginalized out. Predictive uncertainty is quantified by the average marginal posterior entropy across targets:
\begin{equation}
    U(\mathcal{E})
    =
    -\frac{1}{L}
    \sum_{j=1}^{L}
    \sum_{y\in\Omega_{Y_j}}
    p_j(y\mid\mathcal{E})
    \log_2 p_j(y\mid\mathcal{E}).
    \label{eq:target_uncertainty}
\end{equation}

When inferred target posteriors exhibit substantial ambiguity, our approach activates supplementary evidence retrieval. For each unobserved non-target candidate $X_i \in \mathcal{C}$, it evaluates the expected value of information before querying the actual state via expected information gain:
\begin{equation}
    \begin{aligned}
        &\operatorname{IG}(X_i;\mathcal{E}) = U(\mathcal{E})\\
        &\quad -\sum_{s\in\Omega_i}
        P_{\mathcal{M}}(X_i=s\mid\mathcal{E})\,
        U\!\left(\mathcal{E}\cup\{X_i=s\}\right),
    \end{aligned}
    \label{eq:expected_information_gain}
\end{equation}
where predictive state probabilities $P_{\mathcal{M}}(X_i=s\mid\mathcal{E})$ are inferred from $\mathcal{M}$ under $\mathcal{E}$. Conditioning on $\mathcal{E}$ down-ranks redundant variables and prioritizes candidates offering the largest expected entropy reduction for acquisition from available sources. Incorporating newly acquired observations yields an updated evidence set $\mathcal{E}^{+}$, upon which target posteriors and uncertainty are refreshed prior to generation.

\subsection{Memory-Augmented LLM Inference}
Finally, our framework combines the original document and query with structured probabilistic context inferred from $\mathcal{M}$—summarizing the active evidence $\mathcal{E}^{+}$, updated target posteriors, and remaining predictive uncertainty—to condition LLM reasoning. Combining textual context with explicit probabilistic beliefs enables the LLM to synthesize document-level cues with corpus-level statistical regularities in its final prediction.

\section{Experiments}

\subsection{Experimental Setup}
We evaluate our framework on SimSUM \cite{rabaey2025simsum}, a simulated benchmark pairing structured clinical variables with unstructured notes. Using 8,000 records for knowledge base (KB) construction and 2,000 held-out records for testing, we predict infection, pneumonia, antibiotic use, and days at home across six API-accessed LLMs \cite{deepseek2026v4flash0731,qwen2026v38flash,xiaomi2026mimov25pro,anthropic2026haiku55official,openai2026gpt6official,google2026gemini35flashliteofficial}.

We compare our method against Vector RAG, LightRAG \cite{guo2025lightrag}, and HyperGraphRAG \cite{luo2025hypergraphrag} under identical splits within each LLM group. Performance is evaluated by per-target accuracy alongside recorded KB construction time ($T_{\mathrm{KB}}$) and mean per-query retrieval ($T_{\mathrm{ret}}$) and generation ($T_{\mathrm{gen}}$) latencies. For our framework, $T_{\mathrm{ret}}$ covers both query-time evidence extraction and PGM inference; API timings include service overhead.

\begin{table}[t]
    \centering
    \caption{Performance of ablation study. Bold indicates the better result within each LLM group.}
    \label{tab:ablation_study}
    \setlength{\tabcolsep}{2pt}
    \renewcommand{\arraystretch}{1.12}
    \fontsize{7.5}{9}\selectfont
    \begin{tabular*}{\columnwidth}{@{\extracolsep{\fill}}llrrrr@{}}
        \toprule
        \multirow{2}{*}{LLM} & \multirow{2}{*}{Setting}
        & \multicolumn{4}{c}{Accuracy (\%) $\uparrow$} \\
        \cmidrule(lr){3-6}
        & & Inf. & Pneu. & Anti. & Days \\
        \midrule
        \multirow{2}{*}{\shortstack[l]{DeepSeek-\\V4-Flash}}
        & w/o Memory
        & 72.95 & 95.95 & \textbf{78.05} & 12.45 \\
        & w/ Memory
        & \textbf{79.10} & \textbf{98.10} & 77.80 & \textbf{27.30} \\
        \midrule
        \multirow{2}{*}{\shortstack[l]{Qwen3.8-\\Flash}}
        & w/o Memory
        & 73.90 & 97.45 & 79.00 & 23.45 \\
        & w/ Memory
        & \textbf{86.10} & \textbf{99.10} & \textbf{80.10} & \textbf{28.50} \\
        \midrule
        \multirow{2}{*}{GPT-6 Luna}
        & w/o Memory
        & 73.65 & 96.65 & \textbf{79.80} & 25.10 \\
        & w/ Memory
        & \textbf{80.05} & \textbf{98.55} & 79.50 & \textbf{28.35} \\
        \bottomrule
    \end{tabular*}
\end{table}

\subsection{Overall Performance}
Table~\ref{tab:overall_performance} reports accuracy and efficiency across all six LLMs. Our framework achieves the highest days-at-home accuracy on every backbone, exceeding the strongest baseline by 1.85--6.20 percentage points. This consistent advantage on the multi-class days-at-home target highlights the benefit of modeling joint cross-record dependencies rather than relying solely on local semantic similarity. Strong gains also extend to binary targets: on Qwen3.8-Flash and Gemini 3.5 Flash-Lite, our method leads on all four targets simultaneously, reaching 86.10\% infection accuracy on Qwen3.8-Flash (+13.00 percentage points over the strongest baseline), while individual binary targets exhibit modest backbone dependence.

Our approach also delivers strong efficiency advantages over graph-based baselines, reducing $T_{\mathrm{KB}}$ by 72.4\% vs.\ LightRAG and 41.2\% vs.\ HyperGraphRAG on MiMo-V2.5-Pro while accelerating retrieval by 2.60--9.81$\times$ over HyperGraphRAG across all six LLMs even when query preprocessing is included. Furthermore, because concise probabilistic summaries avoid lengthy, noisy passages, our method attains the fastest or second-fastest $T_{\mathrm{gen}}$ on five of six backbones. Crucially, the probabilistic memory is learned purely on CPU without requiring local GPU acceleration, unlike neural embedding pipelines, reducing hardware dependence while preserving strong predictive performance.

\subsection{Ablation Study}
Table~\ref{tab:ablation_study} isolates the contribution of Bayesian graphical memory by comparing standalone LLM prediction (\emph{w/o Memory}) against the memory-augmented pipeline (\emph{w/ Memory}) across DeepSeek-V4-Flash, Qwen3.8-Flash, and GPT-6 Luna. Incorporating probabilistic graphical memory improves infection accuracy by 6.15--12.20 percentage points and days-at-home accuracy by 3.25--14.85 percentage points, while consistently lifting pneumonia accuracy across all three backbones. Antibiotic-use accuracy improves on Qwen3.8-Flash with minor variation on the other two models, confirming that explicit probabilistic posteriors provide valuable complementary reasoning signals across targets.

\subsection{Evidence Selection and Interpretability}
We evaluate active evidence selection with DeepSeek-V4-Flash across the 2,000 test records under controlled partial observability, masking subsets of observed non-target evidence and their textual mentions while keeping the memory fixed. We compare \emph{Masked Evidence} (without acquisition) against \emph{With Supplementation}, where ambiguous posteriors trigger expected-information-gain ranking to recover available missing observations and refresh posteriors before regenerating the prediction.

\begin{table}[b]
    \centering
    \caption{Performance of evidence selection and interpretability.}
    \label{tab:evidence_supplementation}
    \setlength{\tabcolsep}{3pt}
    \renewcommand{\arraystretch}{1.12}
    \fontsize{7.5}{9}\selectfont
    \begin{tabular*}{\columnwidth}{@{\extracolsep{\fill}}lrrrr@{}}
        \toprule
        \multirow{2}{*}{Setting}
        & \multicolumn{4}{c}{Accuracy (\%) $\uparrow$} \\
        \cmidrule(lr){2-5}
        & Inf. & Pneu. & Anti. & Days \\
        \midrule
        Masked Evidence
        & 65.90 & 91.85 & 67.00 & 23.60 \\
        With Supplementation
        & \textbf{66.90} & \textbf{92.05}
        & \textbf{69.00} & \textbf{24.25} \\
        \midrule
        Improvement
        & +1.00 & +0.20 & +2.00 & +0.65 \\
        \bottomrule
    \end{tabular*}
\end{table}

As summarized in Table~\ref{tab:evidence_supplementation}, targeted supplementation improves all four targets over the full test set by +1.00, +0.20, +2.00, and +0.65 percentage points, while acquiring supplementary observations for only 697 records (34.85\%). This demonstrates that entropy-guided prioritization concentrates retrieval effort on ambiguous cases and translates directly into higher predictive accuracy under incomplete evidence.

\subsection{Incremental Memory Updating}
To examine continual updating without LLM fine-tuning, we scale historical records from 2,000 to 8,000 in increments of 2,000 and refresh the probabilistic memory at each scale while keeping the extraction schema, DeepSeek-V4-Flash backbone, and 2,000-record test split fixed.

\begin{table}[t]
    \centering
    \caption{Performance of incremental memory updating.}
    \label{tab:memory_updating}
    \setlength{\tabcolsep}{3pt}
    \renewcommand{\arraystretch}{1.12}
    \fontsize{7.5}{9}\selectfont
    \begin{tabular*}{\columnwidth}{@{\extracolsep{\fill}}rrrrr@{}}
        \toprule
        \multirow{2}{*}{Records}
        & \multicolumn{4}{c}{Accuracy (\%) $\uparrow$} \\
        \cmidrule(lr){2-5}
        & Inf. & Pneu. & Anti. & Days \\
        \midrule
        2,000
        & 73.90 & 97.90 & 76.10 & 26.00 \\
        4,000
        & 76.70 & 98.30 & 76.30 & 26.10 \\
        6,000
        & 77.10 & \textbf{98.60} & 77.40 & \textbf{28.50} \\
        8,000
        & \textbf{79.10} & 98.10 & \textbf{77.80} & 27.30 \\
        \bottomrule
    \end{tabular*}
\end{table}

As reported in Table~\ref{tab:memory_updating}, infection and antibiotic-use accuracy rise monotonically from 73.90\% to 79.10\% and from 76.10\% to 77.80\%, respectively, while pneumonia and days-at-home accuracy peak at 6,000 records before stabilizing at 8,000 records, demonstrating effective non-parametric memory refreshing without updating LLM weights.

\section{Conclusion}
This paper presented an active retrieval-augmented framework built upon updatable Bayesian graphical memory. By combining Bayesian posterior inference with expected-information-gain evidence selection, our approach quantifies target uncertainty, prioritizes informative missing observations, and supplies concise probabilistic context for LLM prediction. Experiments on SimSUM across six LLM backbones confirm consistent accuracy gains, CPU-efficient memory construction, effective evidence supplementation, and continual updating without LLM fine-tuning. Beyond clinical records, this graphical memory paradigm naturally extends to broader knowledge-intensive domains involving structured-unstructured historical records and partial observability, such as financial risk analysis, industrial diagnostics, and multi-turn interactive decision support. Comprehensive algorithmic specifications, theoretical analyses, and broader multi-domain evaluations will be presented in the upcoming full version of this work.

\bibliographystyle{Template/IEEEbib}
\bibliography{reference}

\end{document}